\documentclass[11pt]{article}

\usepackage[preprint]{acl}
\usepackage{hyperref}

\usepackage{times}
\usepackage{latexsym}
\usepackage{booktabs}
\usepackage[T1]{fontenc}

\usepackage[utf8]{inputenc}

\usepackage{microtype}

\usepackage{inconsolata}

\usepackage{graphicx}

\usepackage{float}

\usepackage{listings}
\usepackage{xcolor}

\title{Trace Triage: Learning to Route Recovery for Failed Agent Executions}

\author{
  \textbf{Akash Bonagiri\thanks{Corresponding author:
  \texttt{sbonagiri@ucdavis.edu}.}, Kavin Agarwal, Fahim Islam, Gerard Janno Anderias,} \\
  \textbf{Daivik Bhardwaj, Gezheng Kang, Yurun Shi, Devang Borkar,} \\
  \textbf{Setareh Rafatirad, Houman Homayoun} \\
  University of California, Davis \\
  Davis, CA 95616, USA
}

\begin{document}
\maketitle

\begin{abstract}
We introduce \textbf{Trace Triage}, the task of predicting a recovery action for a failed LLM-based execution trace. Our six-action taxonomy covers local repair, retry, replan, retrieve-more, tool-fix, and escalate. We release 1,212 failed traces spanning mathematical reasoning, code generation, search-based question answering, and medical browsing, labeled through validated local repairs and human auditing of automated pre-labels. Trace content predicts recovery actions beyond the domain prior, and a lightweight TF-IDF random-forest classifier outperforms the tested few-shot LLM classifiers within distribution. Offline recovery simulation yields a modest improvement over domain-only routing and tested fixed-action policies. Human-label routing reaches $45.1\%$, while an empirical oracle over evaluated implementations reaches $54.9\%$. The evaluation assumes access to validated local edits. Replanning-related prediction errors motivate further study, but their contribution to the oracle gap is unquantified. We provide a task, dataset, and baselines for learned recovery routing.

\end{abstract}

\section{Introduction}

Large language model (LLM) agents now execute multi-step tasks ~\citep{patil2024gorilla,zhou2024webarena,liu2024agentbench, wang2023voyager, wu2023autogenenablingnextgenllm, wu2022promptchainer} involving
reasoning, tool use, and environment interaction ~\citep{shridhar2020alfworld, yao2022webshop}, and they fail often
~\citep{cemri2026multi,trivedi2024appworld,yao2022react}.
A substantial body of recent work addresses these failures through
\emph{recovery}: Self-Refine~\citep{madaan2023self} rewrites outputs from
self-generated feedback, Reflexion~\citep{shinn2023reflexion} stores reflective
critiques for retry, and counterfactual-repair methods ~\citep{zhang2026agentracer,zhang2025agent} edit the specific step
that caused the failure. Each of these methods is effective in its setting, but
each commits to a \emph{single} recovery strategy applied uniformly to every
failure: Self-Refine always rewrites, Reflexion always reflects, and local-repair
methods always attempt a local edit.

This uniformity ignores a basic observation: failures are not all alike~\citep{cemri2026multi,zhu2025llm}. A
failure caused by a transient formatting error is best handled by a simple retry~\citep{xiong2025butterfly,chen2024teaching}. A failure caused by a fundamentally wrong plan will not be fixed by a
local edit and instead requires a full replan~\citep{valmeekam2023planning, yao2023tree, zhou2023language, xie2024travelplanner, sun2023adaplanner}. A failure caused by missing
evidence requires additional retrieval ~\citep {lewis2020retrieval}, not additional reasoning ~\citep{gou2024critic,asai2024self, jiang2023active}. Applying one
fixed recovery strategy across all of these is, at best, wasteful and, at worst,
actively harmful-global rewriting can discard correct intermediate reasoning ~\citep{huang2024large, tang2024code},
and repeated retries on an unrecoverable failure consume compute for no gain ~\citep{olausson2024self, stechly2025self}.

We therefore introduce a prior question that existing recovery methods skip:
\emph{given a failed LLM-based execution trace, which recovery action should we apply?} We
call this task \textbf{Trace Triage}. Rather than proposing yet another recovery
mechanism, Trace Triage is a routing layer that sits above the recovery
mechanisms a system already possesses, selecting the action most likely to fix
each specific failure. We define a six-action recovery taxonomy-\textsc{local
repair}, \textsc{retry}, \textsc{replan}, \textsc{retrieve-more},
\textsc{tool-fix}, and \textsc{escalate}-construct a labeled dataset of
$1{,}212$ real failed traces spanning mathematical reasoning, code generation,
search-based question answering, and medical browsing, and evaluate whether the
annotated recovery action can be predicted from a failed trace and whether doing
so improves recovery.


Our primary result is recovery-action predictability beyond the domain prior; offline recovery provides supporting validation. Tables~\ref{tab:classification} and~\ref{tab:recovery} report the classification and recovery comparisons.

\paragraph{Contributions.}
We formulate recovery-action prediction over a six-action taxonomy; release a labeled dataset with a human-audited subset; and provide reproducible classical, embedding, and LLM classification baselines and offline recovery comparisons. We position this work as a \textbf{Resources and Evaluation} contribution. Replanning-related discrimination remains an important challenge; live deployment evaluation is outside the present scope.


\paragraph{Code and data.} Released artifacts and reproduction instructions are available at \url{https://github.com/FahimIslam731/TraceTriage}.

\section{Related Work}

\paragraph{Recovery mechanisms.}
Self-Refine~\citep{madaan2023self,zelikman2022star} revises outputs using model feedback; Reflexion~\citep{shinn2023reflexion} stores critiques across attempts; and Self-Reflection~\citep{renze2024self} diagnoses errors before re-answering. CRITIC~\citep{gou2024critic} uses external tools to validate and revise outputs, while self-debugging repairs code from execution feedback~\citep{chen2024teaching,welleck2022generating,zhong2024debug}. Trace Triage complements these mechanisms by selecting which recovery action to execute.

\paragraph{Failure attribution.}
MAST~\citep{cemri2026multi} categorizes multi-agent failures, and Who\&When~\citep{zhang2025agent} evaluates step-level attribution. Counterfactual methods intervene on a failure-inducing step and re-execute to validate repairs~\citep{zhang2026agentracer,zhang2025agent}. The CausalFlow framework supplies the validated single-step repairs used for our automatic \textsc{Local Repair} labels~\citep{bonagiri2026causalflow}. These methods ask where a failure occurred and how to repair a step; triage asks which recovery action to attempt.

Trace Triage is, structurally, a routing problem, and it inherits intuitions from
work that routes queries to the cheapest sufficient resource.
FrugalGPT~\citep{chen2023frugalgptuselargelanguage} cascades LLMs of increasing cost to control
inference spend, and RouteLLM~\citep{ong2025routellm} routes queries between a
strong and a weak model based on predicted difficulty. These methods route over
\emph{models}; Trace Triage routes over \emph{recovery actions} for already-failed
executions. The shared principle is that a learned, lightweight router can
allocate expensive operations only where they are warranted~\citep{ding2024hybrid, schick2023toolformer}-in our setting,
reserving costly recovery such as additional retrieval or full replanning for the
failures likely to benefit, while handling the rest with cheap actions such as
retry or local repair.

\paragraph{Process supervision.}
Process reward models score intermediate-step quality~\citep{uesato2022solving,lightman2024let,wang2022pinto,wang2024math}, while preference optimization assigns credit at the trajectory or response level~\citep{rafailov2023direct}. Trace Triage instead predicts a recovery action; process scores could supply classifier features.

Existing work either applies a fixed recovery strategy
\citep{madaan2023self,shinn2023reflexion,renze2024self},
localizes failures without selecting a recovery
\citep{cemri2026multi,zhang2025agent}, or routes over models rather than recovery
actions \citep{chen2023frugalgptuselargelanguage,ong2025routellm}. Trace Triage contributes a supervised,
post-hoc recovery-action selection task over failed agent traces,
a released label set with a human-audited subset, and an evaluation of downstream
recovery and cost implications of trace-level routing ~\citep{vuddanti2025paladin, zhou2025shielda, hill2026grace, zhu2025llm, kadu2025reflexgrad}.
\section{Task Formulation}
\label{sec:task}

\subsection{Problem Statement}

We consider an LLM agent that attempts a task instance $x$ by producing an
execution trace
\[
  \tau = (s_1, s_2, \dots, s_T),
\]
where each step $s_t$ is a typed action-a reasoning step, a tool call, a tool
response, or a final answer-together with its dependencies on earlier steps \citep{besta2024graph}. A
task-specific verifier $V(\tau, x) \in \{0, 1\}$ indicates success or failure.
We restrict attention to \emph{failed} traces, i.e.\ those with $V(\tau, x) = 0$.

Given a failed trace $\tau$, the \textbf{Trace Triage} task is to predict the
recovery action $a \in \mathcal{A}$ most likely to convert the failure into a
success if applied:
\[
  f : \tau \;\longmapsto\; a \in \mathcal{A},
\]
where $\mathcal{A}$ is a fixed taxonomy of recovery actions
(Section~\ref{sec:taxonomy}). Crucially, the prediction is made from the trace
alone; the gold answer is not available at triage time, mirroring deployment,
where a system observes that an execution failed (via the verifier) but does not
know the correct output.

This formulation deliberately separates \emph{recovery-action selection} from
\emph{recovery-action execution}. Existing methods such as
Self-Refine~\citep{madaan2023self} and Reflexion~\citep{shinn2023reflexion}
fix the action in advance and execute it on every failure; Trace Triage predicts
which action to execute. The two are composable: a triage classifier can dispatch
to any underlying recovery mechanism a system implements.

\subsection{Recovery-Action Taxonomy}
\label{sec:taxonomy}
The actions and their decision criteria are given in Table~\ref{tab:taxonomy}.
The existing classification rules distinguish \textsc{Tool-Fix} from
\textsc{Local Repair} by the role of the tool: an explicit tool error that
causes the failure favors \textsc{Tool-Fix}, whereas a reasoning error about
the output of a correctly used tool favors \textsc{Local Repair}. The broad
definitions overlap for some tool-argument errors; these rules clarify the
operational distinction without introducing a new annotation criterion.

\begin{table*}[t]
\centering
\small
\begin{tabular}{@{}llp{0.64\textwidth}@{}}
\toprule
\textbf{Action} & \textbf{Mechanism} & \textbf{Applies when the failure is caused by\ldots} \\
\midrule
\textsc{Local Repair} & Edit one step & a localized error (a single miscalculated value, a wrong tool argument, a faulty conditional) that a minimal edit to one step would correct. \\
\textsc{Retry} & Resample & stochastic generation, a formatting slip, or transient instability; the approach is sound and a fresh sample is likely to succeed. \\
\textsc{Replan} & Regenerate strategy & a fundamentally wrong plan or solution path; local edits cannot recover the trajectory and a new strategy is required. \\
\textsc{Retrieve-More} & Gather evidence & missing or insufficient external information; the reasoning is sound but the necessary facts were never gathered. \\
\textsc{Tool-Fix} & Correct tool use & an incorrect tool choice, malformed tool arguments, or a tool-execution error rather than a reasoning error. \\
\textsc{Escalate} & Defer to human & a failure that is ambiguous, unverifiable, or unsafe to resolve automatically; no cheap action is expected to succeed. \\
\bottomrule
\end{tabular}
\caption{The six-action recovery taxonomy. Each action maps to a distinct
recovery mechanism with a distinct cost, and the decision criterion specifies the
failure condition under which the action is appropriate.}
\label{tab:taxonomy}
\end{table*}

\paragraph{Why these six actions.}
The taxonomy is grounded in the recovery mechanisms that agent systems 
implement, rather than being chosen for descriptive completeness. \textsc{Local Repair},
\textsc{Retry}, and \textsc{Replan} correspond directly to the dominant families
of repair ~\citep{jimenez2024swe} in the literature-targeted single-step
intervention ~\citep{wei2022chain}, resampling, and full regeneration, respectively-and
\textsc{Retrieve-More} and \textsc{Tool-Fix} capture the two failure modes
specific to tool-using and retrieval-augmented agents \citep{schick2023toolformer, qiao2024making}. \textsc{Escalate} is the
necessary terminal action for failures that no automated recovery is expected to resolve. Each action is \emph{decision-relevant}: it triggers a different
downstream operation with a different cost, so misrouting between any two of them has a real consequence. We deliberately avoid finer-grained distinctions when they would not
change the recovery mechanism dispatched (e.g., splitting \textsc{Tool-Fix}
into argument errors versus selection errors), since such distinctions
increase label ambiguity without improving the routing decision. The
taxonomy's granularity is therefore set by decision-relevance: two failures
share an action if and only if they dispatch the same recovery operation.
The six actions are not intended to exhaust all possible recovery behaviors.
For example, recovery may involve sequential or compositional actions,
switching to an alternative tool, or requesting clarification from a user.
Extending the taxonomy to support such recovery strategies is an important
direction for future work.

\subsection{Domain-Conditional Action Sets}
\label{sec:domain-actions}

Not every action is physically available in every domain ~\citep{shridhar2020alfworld}. A purely
reasoning-based task such as grade-school math has no external tools to fix and no
evidence to retrieve ~\citep{cobbe2021trainingverifierssolvemath, valmeekam2023planning}, so \textsc{Tool-Fix} and \textsc{Retrieve-More} do not apply
there; a code-generation task admits \textsc{Tool-Fix} (e.g.\ execution errors)
but not \textsc{Retrieve-More}; and search-based tasks admit all six. We therefore
define a domain-conditional action set $\mathcal{A}_d \subseteq \mathcal{A}$ for each domain $d$, given in Table~\ref{tab:domain-actions}. The classifier is
trained as a single model over the full action space $\mathcal{A}$, and the
domain-conditional set is applied as an inference-time mask, restricting
predictions to the actions valid for the trace's domain. This reflects deployment reality-a system knows which recovery mechanisms it has available for a given task type-while keeping the learned model domain-general ~\citep{shinn2023reflexion}.

\begin{table}[t]
\centering
\small
\begin{tabular}{@{}p{0.30\columnwidth}p{0.64\columnwidth}@{}}
\toprule
\textbf{Domain} & \textbf{Applicable actions $\mathcal{A}_d$} \\
\midrule
Math (GSM8K)        & \textsc{Local Repair}, \textsc{Retry}, \textsc{Replan}, \textsc{Escalate} \\
Code (MBPP)         & \textsc{Local Repair}, \textsc{Retry}, \textsc{Replan}, \textsc{Escalate}, \textsc{Tool-Fix} \\
Search QA (SealQA)  & \textsc{Local Repair}, \textsc{Retry}, \textsc{Replan}, \textsc{Retrieve-More}, \textsc{Tool-Fix}, \textsc{Escalate} \\
Med.\ Browse        & \textsc{Local Repair}, \textsc{Retry}, \textsc{Replan}, \textsc{Retrieve-More}, \textsc{Tool-Fix}, \textsc{Escalate} \\
\bottomrule
\end{tabular}
\caption{Domain-conditional action sets. Each row explicitly lists the action set used for its domain.}
\label{tab:domain-actions}
\end{table}

\subsection{Evaluation}
\label{sec:task-eval}

We evaluate Trace Triage along two axes. The first is \emph{classification}: how
accurately the predicted action matches a gold recovery label, reported as
macro-F1 to account for class imbalance across actions
(Section~\ref{sec:results}). The second is \emph{downstream recovery}: whether
applying the predicted action actually recovers the failure. For the latter we
simulate each recovery action on each failed trace, recording success, cost, and
latency, and compare a triage-routing policy against fixed single-action policies (Table~\ref{tab:recovery}),
a domain-conditional baseline that always selects the modal action per domain, and
an oracle that selects a known-successful action where one exists. The oracle
provides an empirical upper bound over the evaluated actions and their
implementations, quantifying headroom within this evaluation. We provide further details on the cost-performance tradeoffs and plot the Pareto frontier for these policies in Appendix~\ref{app:cost}.

\section{Dataset}
\label{sec:dataset}

\subsection{Source Traces}

Our traces are drawn from failed LLM-based task executions across
four primary benchmarks, supplemented by two auxiliary benchmarks
listed below. The primary benchmarks span distinct task structures: single-turn
mathematical reasoning (GSM8K;
\citealp{cobbe2021trainingverifierssolvemath}), Python code generation
(MBPP; \citealp{austin2021programsynthesislargelanguage}),
search-based question answering (SealQA Hard;
\citealp{pham2026sealqa}), and open-ended medical
browsing (MedBrowseComp;
\citealp{chen2025medbrowsecompbenchmarkingmedicaldeep}). These domains vary in tool usage, reasoning
depth, and degree of environment interaction, which is essential for our purpose:
the recovery actions that are even available differ across them
(Section~\ref{sec:domain-actions}), so a dataset spanning all four is required to
study domain-conditional triage.
\paragraph{Per-domain backbones.}
The underlying model also differs by domain. GSM8K executions use
\texttt{google/gemini-2.0-flash-lite-001}; MBPP uses
\texttt{openai/gpt-5-chat}; and SealQA Hard and MedBrowseComp use
\texttt{google/gemini-3-flash-preview}. Recovery actions are executed
with the same backbone used for the corresponding source domain. Because
domain and backbone are therefore coupled, differences in per-domain
recovery rates may reflect both task characteristics and model capability;
we treat such comparisons descriptively rather than as controlled
cross-domain comparisons.

Each agent produces structured execution traces with explicitly typed steps (reasoning, tool call, tool response, final answer) ~\citep{wei2022chain} and logged inter-step dependencies \citep{yao2022react}. We retain only \emph{failed} traces, i.e.\ those the task verifier
marks incorrect, since these are the executions for which a recovery decision is
needed. This yields \textbf{1{,}212} labeled failed traces (Table~\ref{tab:label-dist}). The full labeled dataset comprises $574$ traces assigned
\textsc{Local Repair} automatically through validated counterfactual
repairs and $638$ traces subjected to LLM pre-labeling and human audit.
Thus, $1{,}212$ denotes the full labeled dataset, whereas $638$ denotes
the human-audited subset. The four primary
benchmarks account for $1{,}204$ of these-MBPP ($472$), MedBrowseComp ($336$),
GSM8K ($250$), and SealQA Hard ($146$)-with the remaining $8$ traces from two
auxiliary benchmarks with negligible failure counts (BrowseComp~\citep{wei2025browsecomp}, $7$; HumanEval~\citep{chen2021humaneval},
$1$), which we exclude from per-domain analyses but retain in the released
dataset.

\subsection{Labeling Pipeline}

Assigning a recovery-action label to a failed trace requires judging which
recovery mechanism would most plausibly succeed. We use a three-stage pipeline ~\citep{madaan2023self}. 

\paragraph{Stage 1: Automatic \textsc{Local Repair} labels.}
A subset of failures admit a validated single-step counterfactual repair generated by the CausalFlow pipeline: there exists a minimal edit to one step that, on re-execution, flips the outcome to success~\citep{bonagiri2026causalflow}. For these traces we assign the \textsc{Local Repair} label automatically on the basis of the validated intervention, without model or human judgment. This yields $574$ \textsc{Local Repair} labels. (A further $13$ traces
receive a \textsc{Local Repair} label from human annotators, as described in the Human Audit stage of our pipeline, despite
not admitting an automatically-validated repair, giving $587$ \textsc{Local
Repair} labels in total; see Table~\ref{tab:label-dist}.)

\paragraph{Stage 2: LLM pre-labeling.}
The remaining $638$ failures, for which no validated local repair exists, are
labeled over the five non-\textsc{Local Repair} actions. Each trace is presented
to two LLM annotators with its problem statement, the agent's incorrect final
answer, verifier feedback, and the execution trace; each model returns an action
label and a one-sentence rationale, restricted to the domain-conditional action
set. We use two models from different providers to avoid single-model bias and
treat their agreement as a confidence signal, routing disagreements to human
adjudication~\citep{bonagiri2026stableval}.

\paragraph{Stage 3: Human audit.}
\label{sec:stage3-human-audit}
Six annotators independently labeled the $638$ traces from Stage~2
under the full six-action taxonomy. Unlike the LLM pre-labeling stage,
human annotation permitted \textsc{Local Repair}; $13$ traces received
this majority label, bringing the total number of \textsc{Local Repair}
labels to $587$. We use the human majority-vote labels as the final
labels for these $638$ traces and to assess agreement with the
automated labeling pipeline. The remaining $574$ traces retain the
automatically validated \textsc{Local Repair} labels from Stage~1.

\subsection{Annotation Quality}
\label{sec:annotation-quality}

\paragraph{Human agreement.}
Inter-annotator agreement among the six human annotators is strong:
$64.1\%$ of traces received a unanimous ($6/6$) label and $84.0\%$
reached at least $5/6$ agreement. Mean pairwise Cohen's $\kappa$
across the fifteen annotator pairs is $0.764$
(range $[0.632, 0.877]$). These results indicate substantial agreement
among the annotators, supporting the consistent application of the
recovery-action taxonomy within the audited subset
(Table~\ref{app:tab:kappa}).


\paragraph{Automated Labeling.}
On the human-labeled subset, we evaluate the automated pre-labeling pipeline against the human majority vote on the five actions available to the pipeline: \textsc{RETRY, REPLAN, RETRIEVE MORE, TOOL FIX,} and \textsc{ESCALATE}. We exclude \textsc{LOCAL REPAIR} from this scalar agreement calculation because the pre-labeling prompt did not permit the pipeline to emit \textsc{LOCAL REPAIR}. Under this five-action evaluation, the automated pipeline reaches 77\% accuracy and Cohen's $\kappa = 0.68$ against the human majority labels. These scalar metrics therefore summarize agreement only over the non-\textsc{LOCAL REPAIR} subset. For completeness, Appendix~\ref{app:automated_validation} also shows a six-action diagnostic confusion matrix including \textsc{LOCAL REPAIR} as a human gold label. The final labels for all 638 audited traces are determined by human majority vote; the remaining 574 traces receive automatically validated \textsc{LOCAL REPAIR} labels.

\subsection{Label Distribution and Splits}

The resulting label distribution is given in
Table~\ref{tab:label-dist}. It is heavily imbalanced: \textsc{Local Repair} is the most frequent
action and \textsc{Escalate} is rare. These frequencies describe the
collected and labeled corpus; they may reflect both the underlying
failures and the labeling procedure. We retain the observed label distribution and use macro-F1 as the primary classification metric because the action labels are strongly imbalanced: macro-F1 gives each evaluated recovery-action class equal weight, preventing the frequent \textsc{Local Repair} class from dominating the score. This choice addresses class imbalance rather than domain imbalance: macro-F1 averages over actions, not domains. Because the domains also differ sharply in difficulty and recoverability, we separately report per-domain classification and recovery results in Appendix~C rather than allowing a single aggregate number to obscure that heterogeneity.
We split the data $80/10/10$ into train, development, and test partitions
($968 / 122 / 122$), stratified by domain and action ~\citep{jami2026stratify}. Only a single trace received a majority \textsc{Escalate} label. We retain the
action in the taxonomy because it is conceptually necessary-some failures are
genuinely unrecoverable by automated means-but we do not draw quantitative
conclusions about \textsc{Escalate} prediction, and we note its scarcity wherever it is relevant. Its rarity is itself informative: across four benchmarks, very few failures were judged wholly unrecoverable \citep{kuhn2023semantic, kadavath2022language}.

\begin{table}[t]
\centering
\small
\begin{tabular}{@{}lr@{}}
\toprule
\textbf{Recovery action} & \textbf{Count} \\
\midrule
\textsc{Local Repair}   & 587 \\
\textsc{Replan}         & 275 \\
\textsc{Retrieve-More}  & 202 \\
\textsc{Tool-Fix}       & 120 \\
\textsc{Retry}          & 27 \\
\textsc{Escalate}       & 1 \\
\midrule
\textbf{Total}          & 1{,}212 \\
\bottomrule
\end{tabular}
\caption{Recovery-action label distribution over the $1{,}212$ failed traces.
The distribution is naturally imbalanced; \textsc{Escalate} is rare, and we treat
it accordingly in evaluation (Section~\ref{sec:results}).}
\label{tab:label-dist}
\end{table}


\section{Experiments and Results}
\label{sec:results}

We evaluate Trace Triage along the two axes defined in
Section~\ref{sec:task-eval}: whether the recovery action can be
\emph{predicted} from a failed trace (Section~\ref{sec:results-clf}), and whether
predicting it \emph{improves recovery} downstream
(Section~\ref{sec:results-recovery}).

\subsection{Can the Recovery Action Be Predicted?}
\label{sec:results-clf}

\paragraph{Setup.}
We train classifiers to map a failed trace to a recovery action over the
$968$-trace training split and evaluate macro-F1 on the held-out test split.
\textsc{Escalate} has no test examples; the per-action results therefore
provide no test-set estimate for this action.
We compare classical text classifiers (TF-IDF features with logistic regression
and random forest), embedding-based classifiers (sentence embeddings with linear
and tree models), and few-shot and zero-shot LLM classifiers from two providers. We provide full model hyperparameters, prompt templates, and training details in Appendix~\ref{app:training}.
Few-shot LLM classification has also been studied in harmful content moderation~\citep{bonagiri2025safer}; here we evaluate it for recovery-action prediction over failed execution traces.
Two baselines anchor the comparison: a \emph{majority} baseline that always
predicts the most frequent action, and a \emph{domain-only} baseline that
predicts the modal action for the trace's domain. The domain-only baseline is the
critical one: beating it demonstrates that the classifier uses trace
\emph{content}, not merely the domain identity, which largely determines the
action distribution.

\paragraph{Results.}

Table~\ref{tab:classification} reports the comparison. TF-IDF + random forest reaches $0.500$ macro-F1 versus $0.292$ for domain-only routing and $0.130$ for the majority baseline, gains of $+0.21$ and $+0.37$. We use it as the primary router: inference requires TF-IDF feature construction and a random-forest prediction, avoiding an additional generative-model invocation.

\begin{table}[t]
\centering
\small
\begin{tabular}{@{}lcc@{}}
\toprule
\textbf{Model} & \textbf{Macro-F1} & \textbf{Acc.} \\
\midrule
Majority baseline            & 0.130 & 0.484 \\
Domain-only baseline         & 0.292 & 0.541 \\
\midrule
LLM zero-shot (best)         & 0.382 & 0.566 \\
LLM few-shot (best)          & 0.414 & 0.525 \\
Embedding + tree             & 0.396 & 0.549 \\
Embedding + SVM              & 0.451 & 0.557 \\
TF-IDF + logistic reg.       & 0.497 & 0.590 \\
\textbf{TF-IDF + random forest} & \textbf{0.500} & \textbf{0.631} \\
\bottomrule
\end{tabular}
\caption{Triage classification on the held-out test set. The best classifier
beats the domain-only baseline by $+0.21$ macro-F1. Classical text classifiers
outperform the tested LLM classifiers in this within-distribution evaluation.}
\label{tab:classification}
\end{table}

The TF-IDF random forest exceeds the strongest tested few-shot LLM classifier ($0.414$ macro-F1). This supports lightweight routing within distribution, but does not establish semantic or causal understanding or rule out gains from fine-tuned neural models.

\paragraph{Which part of the trace carries the signal?}
Table~\ref{tab:input-ablation} evaluates TF-IDF logistic regression. Full-trace input performs best ($0.497$), followed closely by verifier feedback ($0.466$). Trace statistics ($0.314$) and final-answer-only input ($0.130$, equal to the majority baseline) are weaker. These results do not rule out lexical shortcuts.

\begin{table}[t]
\centering
\small
\begin{tabular}{@{}lc@{}}
\toprule
\textbf{Input variant} & \textbf{Macro-F1} \\
\midrule
Final answer only        & 0.130 \\
Trace statistics only    & 0.314 \\
Verifier feedback only   & 0.466 \\
Causal-step neighborhood & 0.484 \\
Full trace               & 0.497 \\
\bottomrule
\end{tabular}
\caption{Input ablation for the TF-IDF logistic-regression classifier. The full
trace achieves the highest macro-F1; verifier feedback alone performs
comparably, while final-answer-only performance is weak in this evaluation.}
\label{tab:input-ablation}
\end{table}

\paragraph{Per-action performance.} Per-action F1 for the best classifier is uneven and revealing:
\textsc{Local Repair} ($0.72$), \textsc{Tool-Fix} ($0.69$), \textsc{Replan}
($0.55$), and \textsc{Retrieve-More} ($0.54$) are predicted with moderate-to-good
accuracy, while \textsc{Retry} ($0.00$, $3$ test instances) is not learnable at
this data scale (Table~\ref{app:tab:perclass}). \textsc{Replan} is consistently the hardest of the
well-supported actions across all models, a pattern we return to in
Section~\ref{sec:discussion}: distinguishing a fundamentally misguided plan from
a locally repairable error is one important difficulty of the task. A complete per-class classification breakdown, confusion matrix, and full input ablation results are provided in Appendix~\ref{app:detailed-results}.

\subsection{Does Triage Improve Recovery?}
\label{sec:results-recovery}

\paragraph{Setup.}
Classification evaluates agreement with recovery-action labels;
downstream evaluation separately measures whether executing the
selected actions recovers failed tasks. The router selects an action,
while the corresponding recovery mechanism performs the intervention. We simulate each recovery
action on each failed trace, recording whether it succeeds, its cost, and its
latency. Detailed execution environments, prompts, and implementations for each recovery action are provided in Appendix~\ref{app:recovery-impl}.
For \textsc{Local Repair}, evaluation applies a previously validated
counterfactual edit supplied by the source attribution pipeline. The reported
recovery results are conditional on access to that edit and do not evaluate
a system's ability to discover and generate a successful local repair. \footnote{Each action is executed using the same model as the original
benchmark agent, so recovery outcomes are directly comparable to the original
executions.} We then compare recovery policies: fixed single-action policies, the
domain-only policy, a triage policy that routes by the classifier's prediction, a
\emph{human-label} policy that routes by the gold label (the recovery rate obtained by perfectly
following the current single-action annotations), and an \emph{oracle} that selects a
known-successful action where one exists (an empirical upper bound over the evaluated actions and
implementations).

\paragraph{Results.}
We treat this downstream simulation as supporting validation of the routing
formulation rather than as the paper's primary quantitative result. The primary
empirical result is the classification finding in
Section~\ref{sec:results-clf}: recovery-action prediction reaches $0.500$ macro-F1 compared with $0.292$ for the domain-only baseline. The simulation asks the narrower follow-up question of whether this predictive signal can translate into improved recovery under our implemented offline recovery mechanisms. Table~\ref{tab:recovery} reports this supporting downstream evaluation. The triage policy recovers $43.6\%$ of failures, an observed, modest improvement over the domain-only baseline ($41.8\%$). No statistical uncertainty or significance test is reported for this comparison. The triage policy also exceeds every fixed single-action policy, the best of which (\textsc{always-local-repair}) recovers $32.9\%$. Human-label routing reaches $45.1\%$, which is the recovery ceiling obtainable by perfectly predicting the single gold action under the current taxonomy and labels. This ceiling is only $3.3$ percentage points above the domain-only policy, so even perfect recovery-action classification under the current labels cannot produce a large absolute gain over that baseline. Trace Triage reaches $43.6\%$, or roughly $97\%$ of the human-label routing recovery rate, making the limited remaining headroom under the current labels itself an informative result. The aggregate recovery rate summarizes outcomes across domains with substantially different recovery rates, ranging from $75.6\%$ on GSM8K to $6.2\%$ on MedBrowseComp (Appendix~C). These differences should not be interpreted as controlled estimates of domain difficulty because benchmark domain and backbone model vary together in our experiments. Per-domain recovery therefore reflects a combination of task structure, model capability, environment behavior, and recovery implementation, and the aggregate result should be interpreted alongside the per-domain breakdown rather than as evidence of uniform recovery effectiveness across domains.

\begin{table}[t]
\centering
\small
\begin{tabular}{@{}lcc@{}}
\toprule
\textbf{Policy} & \textbf{Recovery} & \textbf{Cost (\$)} \\
\midrule
\textsc{always-retry}          & 24.9\% & 0.64 \\
\textsc{always-replan}         & 27.2\% & 0.75 \\
\textsc{always-local-repair}   & 32.9\% & \textbf{0.21} \\
Domain-only baseline           & 41.8\% & 0.83 \\
\midrule
\textbf{Trace Triage (ours)}   & \textbf{43.6\%} & 0.89 \\
\midrule
Human-label routing            & 45.1\% & 0.88 \\
Oracle (evaluated actions)           & 54.9\% & 0.56 \\
\bottomrule
\end{tabular}
\caption{Recovery-policy comparison on held-out failures. Trace Triage exceeds the domain-only baseline by $1.8$ points and approaches the $45.1\%$ human-label routing ceiling, which itself lies only $3.3$ points above the domain-only policy. The larger gap to the $54.9\%$ oracle reflects recovery opportunities not captured by routing to the single annotated action. Recovery numbers are averaged over held-out splits.}
\label{tab:recovery}
\end{table}

\paragraph{Cost.}
Recovery actions differ substantially in cost: \textsc{always-local-repair} is by
far the cheapest (\$0.21) because local edits are short, while retrieval- and
replanning-based recovery cost three to four times as much (Table~\ref{tab:recovery}). Trace Triage does not
minimize cost-it routes for recovery, not frugality-but its cost is comparable
to the domain baseline while recovering more failures. A cost-sensitive variant
that incorporates action cost into the routing objective is a natural extension.

\paragraph{Headroom.}
The oracle recovers $54.9\%$ (Table~\ref{tab:recovery}), leaving an $11$-point gap above Trace Triage. This
gap measures headroom within the evaluated recovery implementations.
The classifier makes replanning-related errors
(Section~\ref{sec:results-clf}), but these classification results alone do not
quantify the contribution of those errors to the downstream oracle gap.

\section{Discussion}
\label{sec:discussion}

\paragraph{Trace content adds routing information.}
The domain-only baseline captures the association between task type and recovery labels. Exceeding this baseline shows that the observed trace provides additional predictive information within the evaluated distribution. The input ablation helps locate that information: full-trace text and verifier feedback outperform final-answer-only input. This supports retaining execution feedback when constructing routing inputs, although the ablation does not identify which particular trace features drive individual predictions. Weak final-answer-only performance is specific to this evaluation and does not establish that final answers are generally uninformative.

\paragraph{What the classical baseline establishes.}
The TF-IDF random forest outperforms the tested few-shot LLM classifiers, making it a useful reference point for subsequent recovery-routing models. Its strength suggests that lexical patterns can support this task without an additional generative-model invocation. However, recurring error strings, tool-output patterns, and dataset-specific cues may explain its performance. The result does not establish semantic or causal understanding, transfer to unseen domains, or the absence of a model-capacity bottleneck. A stronger neural comparison would help determine whether the observed advantage reflects the tested prompting configurations rather than an inherent advantage of classical classifiers.

\paragraph{\textsc{Replan} is the frontier.}
Our classification analysis identifies \textsc{Replan} as an important source of
prediction errors. Its contribution to the gap between oracle recovery
($54.9\%$) and Trace Triage ($43.6\%$) is not quantified by that analysis. Distinguishing failures that
need a new strategy from those amenable to a local fix may require
information about the overall plan beyond localized error cues.
However, our experiments do not establish the cause of this
difficulty or demonstrate that the classifier performs causal reasoning. We therefore identify the distinction between ``locally repairable'' and ``fundamentally misplanned'' as a direction for further investigation in recovery-action routing.

\paragraph{Human-label routing as a reference.}
Human-label routing measures the recovery rate obtained by perfectly following the current single-action annotations. It therefore provides a reference for reproducing those annotations under the evaluated recovery procedures, rather than a general ceiling on recovery. The learned router approaches this reference, suggesting limited remaining recovery headroom from improving agreement with the current labels alone. This interpretation is conditional on the existing evaluation, including access to previously validated local edits, and does not demonstrate autonomous discovery of successful repairs.

\paragraph{Interpreting the empirical oracle.}
The oracle selects a tested action observed to succeed, bounding recovery within the evaluated actions and implementations. Its gap from human-label routing shows that following the annotations does not exhaust the recovery opportunities measured by this evaluation. Confusion involving \textsc{Replan}, local repair, and retrieval motivates investigating these routing decisions, but does not establish which decisions account for most of the downstream gap. A useful next analysis would connect individual routing errors to the recorded intervention outcomes before attributing the remaining headroom to a particular action boundary.



\section{Conclusion}
\label{sec:conclusion}
Trace Triage provides a six-action recovery-routing task, 1,212 labeled failed traces, and classification and offline recovery baselines. Within distribution, trace content predicts actions beyond the domain prior, and TF-IDF random forest outperforms the tested few-shot LLM classifiers. Predicted routing yields a modest recovery gain; the empirical oracle bounds headroom within evaluated implementations. This simulation is supporting validation of the routing formulation under our implemented recovery mechanisms; we do not claim that it establishes effectiveness in live agent deployments or human-in-the-loop settings.
We see two directions as most promising. The first is cost-sensitive routing that
incorporates the differing expense of recovery actions directly into the routing
objective, trading recovery rate against compute in a controllable way. The second is investigating the \textsc{Replan} gap, including whether
signals about the overall soundness of an agent's plan improve routing
beyond the information available in localized failure cues. We release our dataset, taxonomy, and code to support further
work on trace-level recovery.
\section*{Limitations}
\label{sec:limitations}

\textbf{Scale and imbalance.} Our dataset of $1{,}212$ traces is modest and
heavily imbalanced; \textsc{Retry} ($27$) and \textsc{Escalate} ($1$) are too rare
to support reliable conclusions, and absolute numbers may shift with more data.

\textbf{Labels as a proxy.} Gold labels reflect the recovery action humans judged
most appropriate, not a guarantee that it is the unique or optimal one. The
human-label ceiling is therefore relative to our labels, and the oracle-which
credits any action observed to succeed in simulation-bounds only the actions we
implemented. The observed action distribution may also depend on which repairs the
source pipeline can validate and how annotators apply the taxonomy.
Our \textsc{Local Repair} implementation assumes access to a validated
successful edit supplied by the source pipeline; it does not evaluate
whether a deployed system can identify and generate that edit.

\textbf{Simulation fidelity.}
Recovery is evaluated offline by executing the implemented recovery actions and re-checking task-specific automatic verifiers. For GSM8K, success is determined by numeric-answer matching; for MBPP, by executing the generated code against the benchmark test suite; and for the browsing domains, by normalized substring or gold-token-overlap rules (Appendix~\ref{app:recovery-impl}). These simulations validate that the routing formulation can improve recovery under our implemented environment and verifier assumptions, but they do not establish real-world deployment effectiveness. We do not evaluate recovery in a live deployed agent system or through a live human-in-the-loop study. The human annotation audit measures label agreement rather than deployed recovery effectiveness. Live agent and human-in-the-loop validation therefore remain important future work.

\textbf{Coverage and scope.} Traces come from four primary and two auxiliary benchmarks and a small set of
models, and we evaluate a single recovery action applied once per failure. We do
not study multi-agent, embodied, or long-horizon settings, sequential or
compositional recovery, or cross-domain transfer; preliminary analysis suggested
recovery distributions are strongly domain-conditioned, so we scope our claims to
the within-distribution setting and leave transfer to future work.

\textbf{Domain and model confounding.}
Backbone model choices vary across domains, so differences in
per-domain recovery may reflect both task characteristics and model
capabilities. Our evaluation does not isolate these effects;
per-domain recovery comparisons should therefore not be interpreted
as controlled comparisons of domain difficulty.

\textbf{Potential risks.} Trace Triage is a routing layer that decides which
recovery action to attempt on a failed agent execution; it does not itself take
actions in an environment, and our experiments are confined to offline simulation
over logged traces. The main foreseeable risk is misrouting: a classifier that
sends a genuinely unrecoverable or unsafe failure to an automated action (e.g.\
\textsc{Retry} or \textsc{Local Repair}) rather than to \textsc{Escalate} could
waste compute or, in a deployed system, suppress a failure that warranted human
review. We mitigate this in two ways-by including \textsc{Escalate} as an
explicit action and by reporting per-action performance so that the reliability of
each routing decision is visible-but we caution that the rare-action results
(\textsc{Retry}, \textsc{Escalate}) are not reliable enough for safety-critical
deployment, and that a triage classifier should augment rather than replace human
oversight in high-stakes settings. Our released dataset consists of agent
execution traces over public academic benchmarks and contains no personal or
sensitive data.

\bibliography{custom}


\appendix
\section{Annotation Details}
\label{app:annotation}

Table~\ref{tab:label-dist} reports the distribution of recovery-action labels
across the 1,212 failed traces in the combined dataset.

\subsection{Taxonomy Decision Rules}
Annotators assigned each failed trace one recovery action from the six-action
taxonomy using the following decision rules, applied in order:
\begin{enumerate}
  \item \textbf{\textsc{Local Repair}} if the failure is caused by a localized error (such as a math miscalculation, code bug, or incorrect reasoning) that surgically editing a single step resolves, without requiring an overall strategy change.
  \item \textbf{\textsc{Retry}} if the failure is caused by stochastic generation, trivial format mismatch, or minor execution instability, where resampling the same approach is highly likely to succeed.
  \item \textbf{\textsc{Replan}} if the overall strategy or solution path is wrong from the outset, indicating that local step edits cannot recover the trace and the agent must restart with a new plan.
  \item \textbf{\textsc{Retrieve-More}} if the failure is due to a factual knowledge or retrieval gap, where the agent's reasoning was sound but it lacked the external information or evidence required to solve the task.
  \item \textbf{\textsc{Tool-Fix}} if the failure is caused by tool argument mistakes, incorrect tool selection, or explicit tool execution errors (e.g., API errors, sandboxed syntax exceptions).
  \item \textbf{\textsc{Escalate}} if the failure is ambiguous, unsafe, or impossible to verify automatically, requiring manual human review.
\end{enumerate}
Annotators were instructed to prefer the most specific applicable action and to
use \textsc{Escalate} only when no other action was plausible.
This ordering directly mirrors the systematic decision hierarchy provided to the annotators during our training stage to ensure maximal agreement and consistency across domains.

\subsection{Annotator Pool}
All $638$ traces from the LLM pre-labeling stage were labeled under the
full six-action taxonomy by six independent annotators - researchers familiar with autonomous LLM agent
architectures and prompt engineering). Each trace received six independent judgments and the majority vote was taken as the gold label; ties were resolved
by discussion. Annotators participated as project-affiliated researchers; no crowdsourcing platform was used and they were not separately compensated per annotation. They were aware that their labels would be used for this research and released as part of the dataset.

\subsection{Full Pairwise Agreement}

Table~\ref{app:tab:kappa} reports Cohen's $\kappa$ for all fifteen annotator
pairs. Mean pairwise $\kappa$ is $0.764$ (range $[0.632, 0.877]$).

\begin{table}[H]
\centering
\small
\begin{tabular}{@{}llc@{}}
\toprule
\textbf{Annotator A} & \textbf{Annotator B} & \textbf{Cohen's $\kappa$} \\
\midrule
A1 & A2 & 0.782 \\
A1 & A3 & 0.815 \\
A1 & A4 & 0.815 \\
A1 & A5 & 0.673 \\
A1 & A6 & 0.849 \\
A2 & A3 & 0.806 \\
A2 & A4 & 0.806 \\
A2 & A5 & 0.632 \\
A2 & A6 & 0.822 \\
A3 & A4 & 0.796 \\
A3 & A5 & 0.646 \\
A3 & A6 & 0.827 \\
A4 & A5 & 0.650 \\
A4 & A6 & 0.877 \\
A5 & A6 & 0.662 \\
\midrule
\multicolumn{2}{l}{\textbf{Mean}} & \textbf{0.764} \\
\bottomrule
\end{tabular}
\caption{Pairwise inter-annotator agreement (Cohen's $\kappa$) over the six
annotators (anonymized as A1--A6).}
\label{app:tab:kappa}
\end{table}

\begin{figure}[H]
    \centering
    \includegraphics[width=\linewidth]{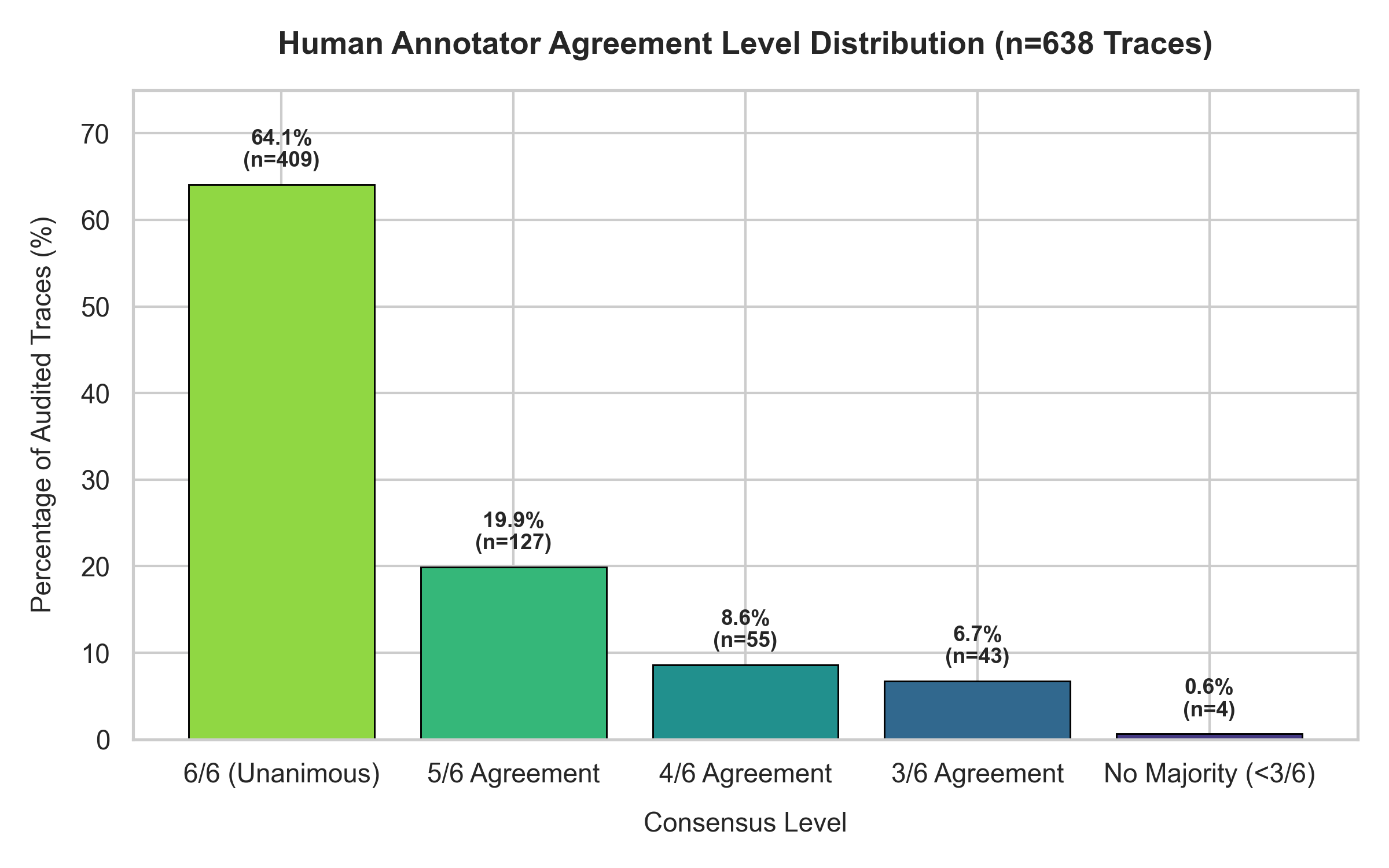}
    \caption{Distribution of human annotator consensus levels across the audited traces ($n=638$).}
    \label{fig:human_agreement}
\end{figure}

Beyond pairwise metrics, Figure~\ref{fig:human_agreement} visualizes the overall consensus distribution among the six annotators, demonstrating that the vast majority of traces ($84\%$) reached a strong majority agreement ($\geq 5/6$).

\subsection{Automated Labeling Validation}
\label{app:automated_validation}
To ensure the scalability of our annotation process, we evaluated the LLM-based labeling pipeline against the human ground truth majority vote.

\begin{figure}[htbp]
    \centering
    \includegraphics[width=\linewidth]{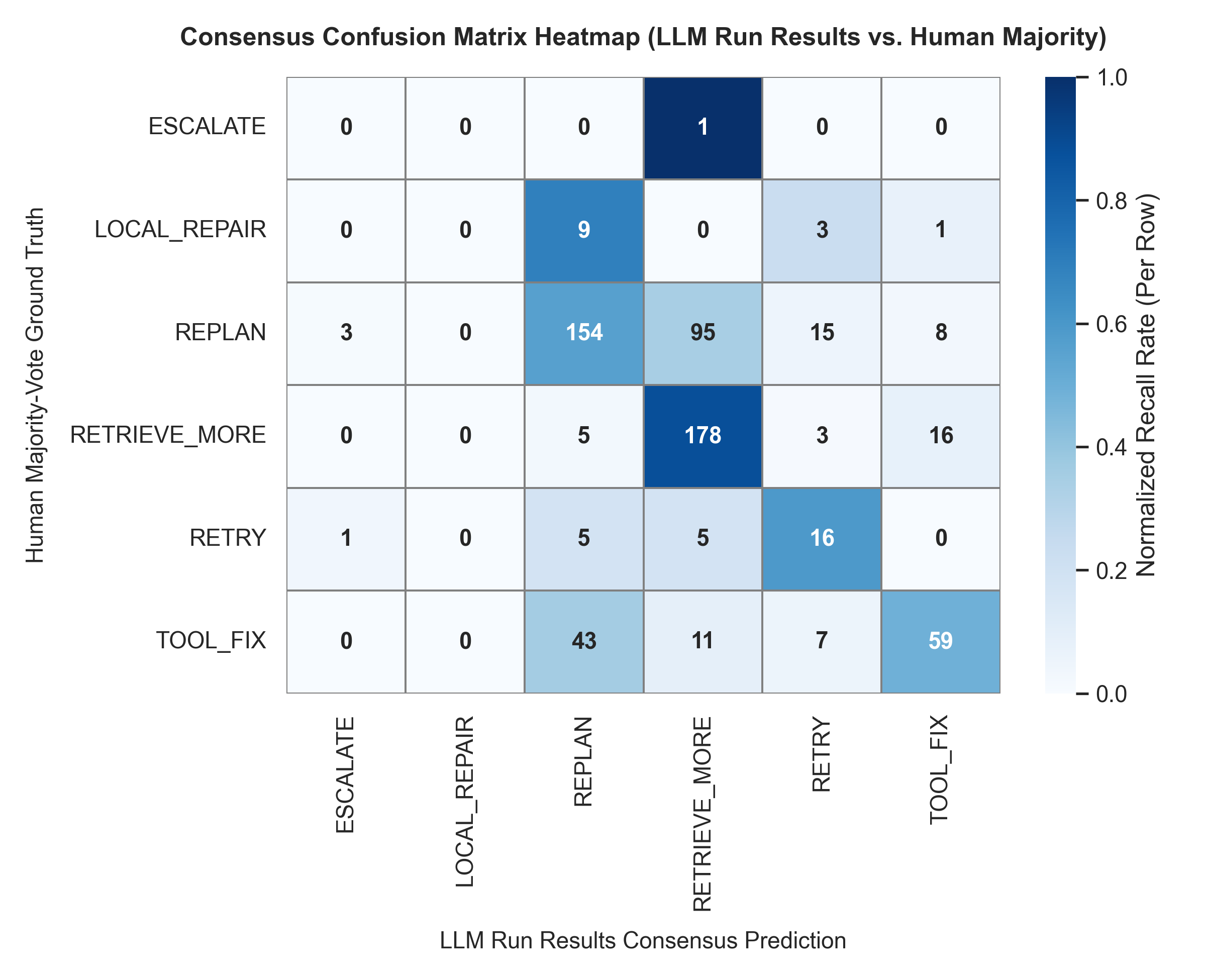}
    \caption{Consensus confusion matrix evaluating the automated LLM data labeling pipeline against the human majority-vote ground truth.}
    \label{fig:llm_confusion}
\end{figure}

Figure~\ref{fig:llm_confusion} provides a six-action confusion matrix comparing the automated pre-labeling pipeline with human majority labels. Unlike the 77\% accuracy and $\kappa = 0.68$ scalar agreement metrics in Section~\ref{sec:annotation-quality}, this matrix includes \textsc{LOCAL REPAIR} as a human gold label in order to show where the five-action automated pipeline failed to cover the final six-action taxonomy. Because \textsc{LOCAL REPAIR} was not an available output action in the automated pre-labeling prompt, the \textsc{LOCAL REPAIR} row should be interpreted as taxonomy-coverage error rather than ordinary classifier confusion. Thus, Figure~\ref{fig:llm_confusion} is a broader diagnostic visualization, while the scalar 77\% / $\kappa = 0.68$ result is computed on the filtered five-action subset.

\subsection{Labeling Prompt}
\label{sec:labelingPrompt}
The LLM pre-labeling stage used the following prompt template, populated per
trace. Both labeling models received the identical template.

\begin{quote}\small\ttfamily
You are reviewing a failed AI agent's attempt at a task.\\[2pt]
Task domain: \{domain\}\\
Problem: \{problem\_statement\}\\
Correct answer: \{gold\_answer\}\\
Agent's answer: \{final\_answer\}\\
Verifier feedback: \{feedback\}\\
Execution trace: \{trace\}\\[2pt]
Applicable actions: \{applicable\_actions\}\\
Choose the single recovery action most likely to fix this failure and give a
one-sentence rationale. Output JSON: \{"action": ..., "rationale": ...\}
\end{quote}

\subsection{Classification Prompt}
The LLM classification stage used the following prompt template, populated per
trace. Both labeling models received identical templates.

\begin{quote}
\small
\begin{lstlisting}
You are a world-class AI agent failure diagnostician, specializing in post-mortem analysis of autonomous agent execution traces. Your job is to read a complete execution trace of an AI agent that FAILED to solve a problem, and determine the single best recovery action that would most likely fix the failure if the agent were re-run.

LOCAL_REPAIR
   A localized error (a single miscalculated value, a wrong tool argument, a faulty conditional) that a minimal edit to one step would correct.
RETRIEVE_MORE
   Missing or insufficient external information; the reasoning is sound but the necessary facts were never gathered.
REPLAN
   A fundamentally wrong plan or solution path; local edits cannot recover the trajectory and a new strategy is required.
TOOL_FIX
   An incorrect tool choice, malformed tool arguments, or a tool-execution error rather than a reasoning error.
RETRY
   Stochastic generation, a formatting slip, or transient instability; the approach is sound and a fresh sample is likely to succeed.
ESCALATE
   A failure that is ambiguous, unverifiable, or unsafe to resolve automatically; no cheap action is expected to succeed.

Follow this sequence to arrive at your classification:
Step 1: Did any tool call produce an explicit error, exception, or failure message?
   If YES and the agent failed because of that error -> TOOL_FIX
Step 2: Is the agent's overall strategy/approach fundamentally wrong?
   If YES, the whole plan needs changing -> REPLAN
Step 3: Did the agent fail due to missing information or insufficient retrieval?
   If YES, more data/searches would fix it -> RETRIEVE_MORE
Step 4: Is there a specific, identifiable step where a localized fix resolves the failure?
   If YES -> LOCAL_REPAIR
Step 5: Was the mistake purely trivial/stochastic (would succeed on re-run)?
   If YES -> RETRY
Step 6: Is the problem beyond the agent's capabilities entirely?
   If YES -> ESCALATE

- Do NOT default to LOCAL_REPAIR when uncertain. Carefully consider REPLAN and RETRIEVE_MORE first.
- REPLAN vs LOCAL_REPAIR: If multiple steps are wrong because the strategy is wrong, choose REPLAN. If only one step is wrong and the strategy is sound, choose LOCAL_REPAIR.
- TOOL_FIX vs LOCAL_REPAIR: If a tool produced an error message and the agent failed because of it, choose TOOL_FIX. If the agent used a tool correctly but made a reasoning error about the tool's output, choose LOCAL_REPAIR.
- RETRY is very rare. If you can pinpoint the exact step that went wrong, it is LOCAL_REPAIR, not RETRY.
\end{lstlisting}
\end{quote}

\section{Model and Training Details}
\label{app:training}
\subsection{Classifiers}
\begin{itemize}
\item \textbf{TF-IDF classifiers.} TF-IDF features are computed over the
trace text and verifier feedback using unigram and bigram tokenisation
(\texttt{ngram\_range}=$(1,2)$), with
\texttt{max\_features}=10{,}000, \texttt{min\_df}=2,
\texttt{max\_df}=0.95, and sublinear TF scaling. Classification is
performed using logistic regression (L-BFGS solver,
\texttt{max\_iter}=1000,
\texttt{class\_weight=balanced}) and random forest classifiers
(\texttt{n\_estimators}=200,
\texttt{class\_weight=balanced}). When structured features are appended,
they are standardised using \texttt{StandardScaler} before
concatenation.

\item \textbf{Embedding classifiers.} Sentence embeddings from OpenAI
\texttt{text-embedding-3-small} (1{,}536 dimensions, accessed via
OpenRouter). Texts are truncated to 25{,}000 characters before encoding
and embedded in batches of 64, followed by
\texttt{StandardScaler} normalisation. Two classification heads are
trained on these embeddings: an RBF kernel SVM
(\texttt{class\_weight=balanced}) and an XGBoost gradient-boosted tree
with \texttt{n\_estimators}=300, \texttt{max\_depth}=4,
\texttt{learning\_rate}=0.05, \texttt{subsample}=0.9, and
\texttt{colsample\_bytree}=0.9. All embedding classifiers share a
deterministic random seed (\texttt{RANDOM\_SEED}=42) for
reproducibility; embeddings are cached to disk and reused across runs.

\item \textbf{LLM classifiers.} Zero-shot and few-shot prompting of
\texttt{google/gemini-3\allowbreak-flash\allowbreak-preview}
(primary), \texttt{openai/gpt-5-mini}, and
\texttt{google/gemini-2.0\allowbreak-flash-lite-001} at temperature 0
(greedy decoding), with $k = 1$ in-context example per class
(6 examples total) for the few-shot setting. Examples are selected
deterministically from the training split using
\texttt{RANDOM\_SEED}=42. Responses are decoded as plain action labels;
a JSON-output mode (action + confidence) is also supported. Generation
is capped at 512 output tokens.

\end{itemize}
  All classifiers were trained on the $968$-trace training split and evaluated on the $122$-trace test split; the development split was used for input-variant selection (choosing among \texttt{full\_trace}, \texttt{final\_answer\_only}, \texttt{verifier\_feedback\_only}, \texttt{trace\_stats\_only}, and \texttt{causal\_neighborhood} views based on macro-F1) and for selecting whether to append structured numerical features to TF-IDF representations.

\subsection{Domain-Conditional Masking}
At inference time, predictions were restricted to the domain-conditional action
set $\mathcal{A}_d$ (Table~\ref{tab:domain-actions}) by masking out-of-set actions
before taking the argmax.

\section{Per-Class and Per-Domain Results}
\label{app:detailed-results}

\subsection{Per-Class Classification Metrics}
Table~\ref{app:tab:perclass} gives per-action precision, recall, and F1 for the
best classifier (TF-IDF random forest) on the test split.

\begin{table}[h]
\centering
\small
\begin{tabular}{@{}lcccc@{}}
\toprule
\textbf{Action} & \textbf{P} & \textbf{R} & \textbf{F1} & \textbf{$n$} \\
\midrule
\textsc{Local Repair}  & 0.796 & 0.661 & 0.722 & 59 \\
\textsc{Tool-Fix}      & 0.643 & 0.750 & 0.692 & 12 \\
\textsc{Replan}        & 0.609 & 0.500 & 0.549 & 28 \\
\textsc{Retrieve-More} & 0.417 & 0.750 & 0.536 & 20 \\
\textsc{Retry}         & 0.000 & 0.000 & 0.000 & 3 \\
\bottomrule
\end{tabular}
\caption{Per-action metrics for the best classifier on the test split.
\textsc{Escalate} does not appear in the test split. \textsc{Retry} has too few
instances ($n=3$) for a reliable estimate.}
\label{app:tab:perclass}
\end{table}

\subsection{Confusion Matrix}

Table~\ref{app:fig:confusion} shows the test-set confusion matrix for the
best classifier. The dominant off-diagonal mass falls in the
\textsc{Replan}/\textsc{Local Repair} and \textsc{Replan}/\textsc{Retrieve-More}
cells, consistent with \textsc{Replan} being the hardest action to separate.

\begin{table}[h]
\centering
\scriptsize 
\setlength{\tabcolsep}{3pt}
\renewcommand{\arraystretch}{0.65}
\begin{tabular}{l | c c c c c}
\toprule
\textbf{True \textbackslash{} Pred} & \textbf{Local Repair} & \textbf{Replan} & \textbf{Ret. More} & \textbf{Retry} & \textbf{Tool Fix} \\
\midrule
\textbf{Local Repair} & \textbf{0.66} & 0.10 & 0.15 & 0.00 & 0.08 \\
\textbf{Replan} & 0.11 & \textbf{0.50} & 0.39 & 0.00 & 0.00 \\
\textbf{Retrieve-More} & 0.15 & 0.10 & \textbf{0.75} & 0.00 & 0.00 \\
\textbf{Retry} & 0.33 & 0.33 & 0.33 & \textbf{0.00} & 0.00 \\
\textbf{Tool Fix} & 0.25 & 0.00 & 0.00 & 0.00 & \textbf{0.75} \\
\bottomrule
\end{tabular}
\caption{Row-normalized test-set confusion matrix for the best classifier (TF-IDF random forest). \textsc{Escalate} is omitted as it does not appear in the test split.}
\label{app:fig:confusion}
\end{table}

\subsection{Per-Domain Breakdown}
Table~\ref{app:tab:perdomain_breakdown} presents the per-domain classification performance (Macro-F1 of the best TF-IDF Random Forest classifier) and the final recovery rate achieved by our Trace Triage routing policy. 
\begin{table}[H]
\centering
\small
\begin{tabular}{@{}lcc@{}}
\toprule
\textbf{Domain} & \textbf{Class. Macro-F1} & \textbf{Triage Recovery} \\
\midrule
GSM8K         & 0.472 & 75.6\% \\
MBPP          & 0.419 & 47.9\% \\
SealQA        & 0.348 & 48.6\% \\
MedBrowseComp & 0.336 & 6.2\% \\
\bottomrule
\end{tabular}
\caption{Per-domain classification macro-F1 and Trace Triage recovery success rate. Recovery varies substantially across domains, from $75.6\%$ on GSM8K to $6.2\%$ on MedBrowseComp. Because domains use different backbone models and execution environments, these values should be interpreted descriptively rather than as controlled estimates of intrinsic domain difficulty.}
\label{app:tab:perdomain_breakdown}
\end{table}

\subsection{Input Ablation Full Breakdown}
Table~\ref{app:tab:ablation_breakdown} presents the full performance breakdown for the TF-IDF classifiers across different input text variants on the test split.

\begin{table}[H]
\centering
\small
\begin{tabular}{@{}lcc@{}}
\toprule
\textbf{Input Variant} & \textbf{LogReg F1} & \textbf{RF F1}\\
\midrule
Full-Trace               & 0.497 & 0.500 \\
Final Answer             & 0.130 & 0.118 \\
Verifier Feedback        & 0.466 & 0.380 \\
Trace Stats              & 0.314 & 0.384 \\
Causal-step neighborhood & 0.484 & 0.391 \\
\bottomrule
\end{tabular}
\caption{Input-ablation results (Macro-F1) for TF-IDF classifiers on the held-out test split, evaluated without structured features. Macro-F1 is the primary metric.}
\label{app:tab:ablation_breakdown}
\end{table}

\section{Recovery Action Implementations}
\label{app:recovery-impl}

Each recovery action was implemented as follows in the recovery simulation, using the same underlying model as the original benchmark agent for that domain.

\begin{itemize}
  \item \textbf{\textsc{Local Repair}.} Our implementation uses a validated counterfactual edit supplied
by the source attribution pipeline. It therefore assumes access
to a successful single-step repair, rather than evaluating whether
a deployed system can identify and generate that repair. Recovery
results should be interpreted conditional on this assumption.

  \item \textbf{\textsc{Retry}.} Re-run the original agent on the same instance at temperature $1.0$ (stochastic resampling with no change to the problem statement or strategy). For MBPP, the generated code is executed against the benchmark test suite in an isolated Docker container; success is determined by whether all assertions pass.

  \item \textbf{\textsc{Replan}.} Re-run the agent at temperature $0.7$ with an explicit instruction to adopt a different strategy, prepended to the problem statement: \emph{``Your previous attempt at this problem was WRONG. Previous (incorrect) answer: \textlangle{}prior answer\textrangle{}. Try a completely different approach or strategy. Do NOT repeat the same steps.''} As with \textsc{Retry}, MBPP responses are evaluated via Docker execution.

  \item \textbf{\textsc{Retrieve-More}.} Allow up to $5$ additional search/open/extract steps before answering (search-based domains only: SealQA, MedBrowseComp, BrowseComp). Each step issues a Serper query, fetches the top-ranked URL, and extracts page text; all retrieved snippets are concatenated into an evidence block supplied to the model at temperature $0.3$.

  \item \textbf{\textsc{Tool-Fix}.} Re-run at temperature $0.0$ with all failed tool calls (steps where \texttt{tool\_call\_result = 0}) extracted from the original trace and prepended as explicit error feedback: \emph{``The previous agent attempt FAILED due to tool errors. Tool errors from the previous attempt: \textlangle{}error list\textrangle{}. Fix the tool usage errors and solve the problem correctly.''} Applied to tool-using domains only (MBPP, SealQA, MedBrowseComp, BrowseComp); MBPP responses are again verified via Docker.

  \item \textbf{\textsc{Escalate}.} No automated recovery is attempted; recorded as cost $0$ and success $0$.
\end{itemize}

Recovery success was determined by domain-specific rule-based verifiers: for GSM8K, the final numeric answer was extracted and compared as a float; for MBPP, generated code was executed against the benchmark test suite in an isolated Docker container and success required all assertions to pass; for SealQA, MedBrowseComp, and BrowseComp, success required either a substring match or $\geq$80\% of gold answer tokens appearing in the predicted answer (after normalization and punctuation removal). Per-action cost and latency were logged from token usage and wall-clock time.

\section{Cost Model}
\label{app:cost}
Per-trace cost is the sum of token costs (input and output) for the recovery attempt, plus any tool or search API charges incurred. Pricing follows OpenRouter published rates as of 2026-05-21, verified against Stage~B back-calculated actuals: \texttt{google/gemini-2.0-flash-lite-001} at \$0.075 per million input tokens and \$0.30 per million output tokens (used for GSM8K); \texttt{google/gemini-3-flash-preview} at \$0.50 per million input tokens and \$3.00 per million output tokens (used for SealQA and MedBrowseComp); and \texttt{openai/gpt-5-chat} at \$1.25 per million input tokens and \$10.00 per million output tokens (used for MBPP). Serper web-search queries consumed by \textsc{RetrieveMore} are drawn from the free tier (2{,}500 queries/month) and are reported at \$0.00 in all cost totals. \textsc{Escalate} and GSM8K \textsc{LocalRepair} skip model calls entirely and therefore incur zero token cost.

\begin{figure}[htbp]
    \centering
    \includegraphics[width=\linewidth]{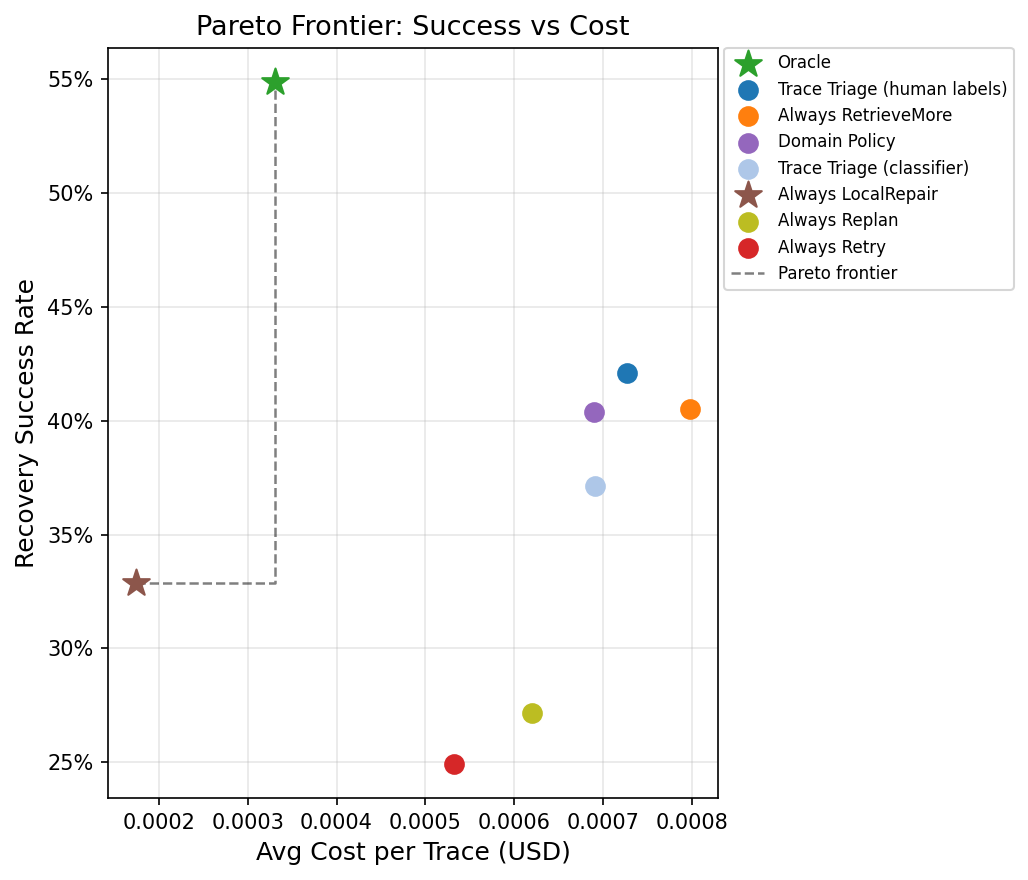}
    \caption{Pareto frontier plotting average recovery success rate against average inference cost per trace (USD).}
    \label{fig:pareto_frontier}
\end{figure}

To explore the relationship between classification routing and inference spend, we map the cost-performance tradeoffs of our method. Figure~\ref{fig:pareto_frontier} highlights the Pareto frontier, demonstrating how Trace Triage optimizes recovery rates relative to average cost constraints compared to both fixed-action baselines and the standard domain policy. 

\section{Code and Data}
\label{app:code-link}
AI assistants were used for coding assistance and manuscript editing/proofreading. All research design, analysis, and claims are the authors. All four primary and two auxiliary source benchmarks are publicly available under their respective research licenses; we release our dataset, taxonomy, and code under CC BY 4.0 for research use. Code, label tables, frozen splits, and reproduction entry points are available at \url{https://github.com/FahimIslam731/TraceTriage}.

\section{Supporting Results Narrative}
\label{app:supporting-narrative}
The following supporting summaries accompany the main results.

\paragraph{Findings.}
We report four results.
\textbf{(1)} Our primary quantitative result is recovery-action predictability: the best classifier reaches $0.50$ macro-F1, substantially above the $0.29$ domain-only baseline (Table~\ref{tab:classification}), showing that trace content, not merely task domain, contains predictive signal about the appropriate recovery. \textbf{(2)} As supporting downstream validation, offline recovery simulation yields a modest improvement: a triage policy recovers $43.6\%$ of failures versus $41.8\%$ for the domain-only baseline (Table~\ref{tab:recovery}), a gain of $1.8$ percentage points. \textbf{(3)} Surface features support lightweight routing: a TF-IDF classifier
outperforms the tested few-shot LLM classifiers
(Table~\ref{tab:classification}) in our within-distribution evaluation, providing a practical routing approach without an additional LLM invocation.
\textbf{(4)} Substantial headroom remains: an oracle that always selects a working action recovers $54.9\%$ (Table~\ref{tab:recovery}), an $11$-point gap over our best router, with replanning-related classification errors motivating further investigation rather than establishing the source of the recovery gap.

\paragraph{Contributions}
\begin{itemize}
  \item We formulate \textbf{Trace Triage}, the task of predicting the
  annotated recovery action for a failed agent trace, reframing agent recovery
  from fixed-strategy application to learned routing.
  \item We release a labeled dataset of 1,212 failed traces across four domains with a six-action recovery taxonomy. The human-audited subset shows strong inter-annotator agreement (mean pairwise Cohen's $\kappa = 0.764$; Table~\ref{app:tab:kappa}). Separately, on the five non-LOCAL\_REPAIR actions that the automated pre-labeling pipeline was allowed to predict, the pipeline agrees with the human majority labels at 77\% accuracy and Cohen's $\kappa = 0.68$. Appendix~\ref{app:automated_validation} reports both this filtered agreement calculation and a six-action diagnostic confusion matrix.
  \item We quantify the recovery headroom that current methods leave
  unrealized, and identify replanning-related discrimination as an important
  open challenge for trace-level recovery routing.
  \item We position this work primarily as a \textbf{Resources and Evaluation} contribution: we define the recovery-routing task, release the labeled dataset and taxonomy, provide reproducible classification and offline recovery baselines, and quantify the remaining recovery headroom. Live deployment evaluation is outside the present scope.
\end{itemize}

Table~\ref{tab:classification} reports the comparison. The best classifier, a TF-IDF + random forest, reaches $0.500$ macro-F1, improving on the domain-only baseline ($0.292$) by $+0.21$ and the majority baseline ($0.130$) by $+0.37$. This is the central classification result: \emph{the recovery action is predictable from trace content well beyond what the domain alone provides}. We intentionally retain TF-IDF + random forest as our primary router. Inference consists only of TF-IDF feature construction and a random-forest prediction, whereas an LLM router would require an additional generative-model invocation for every failed trace. The classical router therefore adds substantially less inference overhead than the tested LLM alternatives and preserves the efficiency motivation of routing expensive recovery mechanisms selectively. We view it not merely as a baseline, but as a practical router for the within-distribution setting studied here.

\paragraph{Recovery should be routed, not fixed.}
The central finding of this work is that the recovery action for a failed LLM-based execution trace is \emph{predictable} and \emph{consequential}: a lightweight classifier recovers the appropriate action from trace content well beyond the domain prior ($0.50$ vs.\ $0.29$ macro-F1) ~\citep{hong2024metagpt}. Our offline simulation provides supporting evidence that acting on this prediction can improve recovery, yielding $43.6\%$ versus $41.8\%$ for the domain-only policy. Many existing recovery approaches focus on a predefined recovery strategy rather than explicitly selecting among recovery actions for each individual failure; our results indicate that this uniformity can leave recovery on the table, and that a thin routing layer over the recovery mechanisms a system already has can capture part of it at low additional inference cost.

\paragraph{Is the result simply that the domain determines the action?}
A natural concern is that recovery actions are so strongly tied to task type that
``predicting the action'' reduces to ``identifying the domain.'' Our experiments
argue against this in two ways. First, the domain-only baseline is explicitly the
comparison the classifier must beat, and it does, by $+0.21$ macro-F1: trace
content carries substantial signal beyond domain identity. Second, the input
ablation shows weak final-answer-only performance ($0.130$), while verifier
feedback and the full trace provide more predictive signal in this evaluation.
These results suggest predictive information beyond domain identity, but do not
establish causal understanding or exclude dataset-specific lexical shortcuts.
At the same time, the domain is genuinely informative, which is why we treat the
domain-conditional action set as a deployment-realistic inference-time constraint
rather than pretending the action is domain-independent.

\paragraph{Surface signal supports lightweight routing.}
The TF-IDF random-forest classifier outperforms the tested few-shot LLM classifiers
($0.50$ vs $0.41$ macro-F1) in our within-distribution evaluation.
This supports using a classical classifier as a low-cost router
without an additional, expensive LLM invocation. This efficiency is intentional: invoking another LLM solely to choose a recovery mechanism would partially offset the computational advantage of routing inexpensive and expensive recovery actions selectively. We interpret this result as evidence that words and phrases in the traces carry useful routing signal, not as proof of semantic or causal understanding. The classifier may exploit recurring error strings, tool-output patterns, or other dataset-specific lexical cues. We have not evaluated whether these cues generalize to unseen domains. Without a fine-tuned neural classifier comparison, our results also do not establish that model capacity is not a bottleneck.

\paragraph{The oracle gap as a research target.}
The distinction between human-label routing and the oracle is important. Human-label routing reaches $45.1\%$: this is the ceiling for a router that perfectly predicts the single annotated recovery action. The oracle, by contrast, reaches $54.9\%$ by selecting any action observed to succeed, revealing recovery opportunities not represented by the single gold label. We therefore report the empirical oracle upper bound over the evaluated implementations alongside our main results because it decomposes the recovery problem into concrete sources of headroom: the domain policy reaches $41.8\%$, learned trace-level routing adds $1.8$ points, perfect routing to the annotated action can reach only $45.1\%$, and an oracle over all tested actions reaches $54.9\%$. The confusion matrix motivates studying replanning-related decisions, including confusion with both local repair and additional retrieval, but does not establish that these decisions account for most of the recovery gap. This decomposition turns ``improve recovery'' into a set of measurable research targets.

\end{document}